\documentclass[a4paper,fleqn]{cas-dc}

\usepackage[numbers]{natbib}
\usepackage{color}
\usepackage{xcolor}
\usepackage{adjustbox}
\usepackage{graphicx}
\usepackage{placeins}
\usepackage{subcaption}

\begin{document}
\let\WriteBookmarks\relax
\def\floatpagepagefraction{1}
\def\textpagefraction{.001}
\renewcommand{\topfraction}{.95}
\renewcommand{\bottomfraction}{.9}
\renewcommand{\textfraction}{.04}
\renewcommand{\floatpagefraction}{.6}
\renewcommand{\dblfloatpagefraction}{.6}

\shorttitle{Explainable Machine Learning for NTL Detection in Power Systems
}

\shortauthors{Nikolaos Pavlidis et~al.}

\title [mode = title]{Explainable Machine Learning for Non-Technical Loss Detection in Power Systems
}

\author[inst1]{Nikolaos Pavlidis}[orcid=0000-0001-9370-5023]
\cormark[1]
\ead{npavlidi@ee.duth.gr}

\author[inst1]{Christos L. Athanasiadis}[orcid=0000-0002-3747-5443]
\ead{cathanas@ee.duth.gr}

\author[inst1]{Vasileios Perifanis}[orcid=0000-0003-3915-9628]
\ead{vperifan@ee.duth.gr}

\author[inst1]{Pavlos S. Efraimidis}[orcid=0000-0003-3749-0165]
\ead{pefraimi@ee.duth.gr}

\author[inst2]{Theofilos A. Papadopoulos}[orcid=0000-0001-6384-1964]
\ead{thpapad@ece.auth.gr}

\affiliation[inst1]{organization={Democritus University of Thrace},
            addressline={Kimmeria}, 
            city={Xanthi},
            postcode={67100}, 
            country={Greece}}

\affiliation[inst2]{organization={Aristotle University of Thessaloniki},
            addressline={Building D, Faculty of Engineering}, 
            city={Thessaloniki},
            postcode={54124}, 
            country={Greece}}

\cortext[cor1]{Corresponding author}
\nonumnote{Author version. Published in Sustainable Energy, Grids and Networks 47 (2026) 102479, \url{https://doi.org/10.1016/j.segan.2026.102479}}

\begin{abstract}
Non-Technical Losses (NTLs), such as electricity theft or metering irregularities, remain a persistent challenge for power distribution systems, leading to substantial financial losses and operational inefficiencies. In this study, we extend previous work on NTL detection by incorporating explainable machine learning (ML) techniques and evaluating emerging model architectures. Using a real-world dataset from the Hellenic Electricity Distribution Network Operator (HEDNO), we perform an in-depth analysis of consumption data collected from traditional meters.
Beyond conventional models, we evaluate the potential of modern transformer-based architectures in capturing complex sequential trends in consumption. A key novelty of this work lies in its focus on explainability: we integrate Shapley values and Permutation Importance to interpret model predictions, offering actionable insights to utility providers and domain experts. Our experimental results demonstrate that ensemble models, particularly CatBoost, achieve strong performance in detecting NTLs, with confirmed NTL cases accounting for over 60\% of the highest-risk customers when the number of customers inspected equals 10\% of the number of confirmed NTL cases. Furthermore, we show that comparable predictive performance can be maintained using a reduced set of carefully selected features, enhancing both efficiency and explainability.
\end{abstract}


\maketitle

\section{Introduction}
In power systems, energy losses are broadly categorized into technical losses (TLs) and non-technical losses (NTLs). TLs refer to the inherent losses associated with the physical characteristics of electrical infrastructure, including transmission and distribution lines, transformers, and other substation equipment. These losses are a natural consequence of energy dissipation in conductors and magnetic components during electricity delivery. Conversely, NTLs stem from non-physical factors and do not originate from the normal operation of the power system. Typical causes of NTLs include human-related activity, such as electricity theft, meter tampering, inaccurate billing, and unmetered consumption \cite{athanasiadis_sm_review}. A growing area of concern also involves the integration of unlicensed distributed energy resources, such as rooftop photovoltaic systems, or violations of contracted capacity limits by consumers. Among these, electricity theft remains the most significant contributor to NTLs, typically involving deliberate manipulation or bypassing of metering infrastructure to reduce or eliminate recorded consumption.

The existence of NTLs poses a significant challenge to the reliable and efficient operation of power utilities worldwide. For utilities, NTLs result in substantial revenue losses, with global estimates suggesting that billions of dollars are lost annually due to unrecovered energy costs \cite{ntl_messinis_tsg_2019}. These financial shortfalls limit utilities' ability to invest in critical infrastructure upgrades, renewable energy integration, and service expansion, perpetuating inefficiencies and compromising grid reliability. However, their impact extends beyond the power sector, affecting economies and societies at large. For example, NTLs contribute to higher electricity tariffs as utilities attempt to offset losses, disproportionately burdening loyal consumers, particularly low-income households, thereby exacerbating issues of energy equity and social injustice.

The extent of NTLs is particularly encountered in developing countries, where weak regulatory oversight, insufficient infrastructure, and socioeconomic challenges intensify the issue. Nonetheless, developed nations also contend with NTLs, albeit typically at lower levels. The following examples highlight the global extent and financial impact of NTLs:
\begin{itemize}
    \item In Brazil, NTLs account for approximately 5\% of the electricity injected into distribution networks. In 2017 alone, these losses resulted in an estimated financial impact of 8.15 billion Brazilian real (BRL), i.e., 2.3 billion EUR , primarily due to theft and fraud \cite{ntl_brazil}. 
    \item In South Africa, the national utility ESKOM reported electricity theft losses of around 350.0 M USD in 2015 \cite{ntl_south_africa}.
    \item Colombia experienced NTLs equivalent to roughly 2.0 M USD  per month in 2011, representing 14.7\% of the total energy generated at the time \cite{Carr2022}.
    \item In Jamaica, the Jamaica Public Service Company Limited (JPS) reported revenue losses of approximately 46.0 M USD in 2013 due to electricity theft, involving an estimated 180,000 unmetered users \cite{Carr2022}.
    \item Pakistan is among the countries with the highest reported NTLs. Annually, about 17\% of electricity is lost in the distribution system, of which only 3–4\% is attributed to technical causes; the remainder stems from non-technical sources such as theft and fraud \cite{ntl_pakistan}.
    \item Even in developed nations, while these losses are a smaller fraction of the gross domestic product compared to developing nations, NTLs still pose a challenge. For example, in the U.S., electricity theft was estimated to cost utilities 6.0 billion USD annually following the 2008 financial crisis, while in China, the annual revenue losses account for 20.0 billion CNY \cite{ntl_us_china}.
\end{itemize}

Based on the above, it is evident that NTL detection represents a critical area of focus for utilities on a global scale.

The rise of Artificial Intelligence (AI) has introduced significant advancements across many domains such as telecommunications~\cite{pavlidis2024federated} and healthcare~\cite{pavlidis2025federated}, and the energy sector is no exception. In the context of NTL detection, machine learning (ML) techniques offer powerful tools for uncovering complex patterns and irregular behaviors that are difficult to detect through conventional methods~\cite{ghori2019performance, ahir2022pattern}. For example, in~\cite{kaminski2025prospecting}, the authors present an AI-based approach that uses satellite images to detect buildings and match them with registered electricity consumers, helping identify unregistered or illegal connections with field tests confirming the method high practical effectiveness. However, despite the increasing availability of consumption and operational data, developing accurate ML-based NTL detection systems remains challenging. A primary difficulty lies in the limited and often unreliable annotation of NTL cases, especially when there are no smart meters (SMs) ~\cite{Awais2021Treating}. Since fraudulent behavior may go unnoticed for extended periods, ground truth labels are frequently delayed, incomplete, or biased, hindering the effective training of supervised models.

In this work, we present a comprehensive machine learning framework for NTL detection using a real-world dataset provided by the Hellenic Electricity Distribution Network Operator (HEDNO) as part of an international data challenge. Our team participated in this challenge, competing against numerous academic and industry teams from around the world, and achieved the 11\textsuperscript{th} place overall. The dataset includes detailed consumption data from traditional meters, as well as operational metadata such as customer representations and service requests. Following an extensive data engineering pipeline, we train and evaluate seven different ML models, ranging from interpretable linear classifiers to state-of-the-art transformer-based architectures. This work extends our previous framework presented in~\cite{perifanis2024towards}, by shifting the initial focus beyond predictive accuracy to explainability of the predictions. In addition, it provides a substantially expanded experimental evaluation through the investigation of novel model architectures and comprehensive explainability analyses based on Shapley values and Permutation Importance. These enhancements improve the transparency and interpretability of the proposed framework, thereby better supporting human decision-making.
 
This is very important in power distribution systems relying on conventional metering infrastructure. In such settings, explainability improves the transparency of ML predictions and supports more informed inspection decisions by utility experts.
Particular attention is given to request-derived and representation-related features, as these variables appear to capture important behavioral and administrative patterns associated with NTL activity and emerge as some of the most influential predictors in the explainability analysis.

Beyond the predictive performance of the proposed models, this work contributes on two complementary levels. From a methodological perspective, we propose a comprehensive machine learning framework for NTL detection that combines extensive feature engineering from consumption, operational, and customer-related data with a comparative evaluation of conventional, ensemble, and Transformer-based learning models. To enhance transparency and facilitate model interpretation, we further integrate explainability techniques, including SHAP values and Permutation Importance, and investigate the impact of feature selection through a SHAP-guided ablation study, demonstrating that competitive predictive performance can be achieved using a substantially reduced feature set. From a practical perspective, the proposed framework is specifically designed for power distribution systems operating without Advanced Metering Infrastructure (AMI), relying on conventional meter readings and operational records that are readily available to many utilities worldwide. As a result, the proposed approach is directly applicable to real-world distribution systems where smart meter deployment remains incomplete.

The rest of this paper is organized as follows: Section~\ref{sec:related_work} reviews related work in NTL detection and explainable ML. Section~\ref{sec:dataset} provides a detailed exploration of the dataset. Section~\ref{sec:methodology} outlines the methodology, including preprocessing steps, model architectures, and evaluation metrics. Section~\ref{sec:results} presents and discusses the experimental results. Finally, Section~\ref{sec:conclusions} concludes the paper and outlines directions for future research.

\section{Related work} \label{sec:related_work}
NTLs detection has been extensively studied in the literature and can be broadly classified into three main methodological categories \cite{messinis2018review}: data-driven approaches, network-based approaches, and hybrid approaches.

\subsection{Data-Oriented Methods}
This category encompasses data-driven techniques that leverage energy consumption data collected from SMs, often enriched with customer-specific information such as demographic, geographic, contractual, or financial attributes. These methods primarily focus on classifying individual consumers as either legitimate or potentially fraudulent by analyzing behavioral anomalies. To this end, a range of statistical and ML models are employed to identify irregular consumption patterns indicative of NTLs.

A wide range of supervised methods has been extensively investigated. Support vector machines (SVMs) have been favored for their ability to manage high-dimensional data and achieve effective class separation \cite{ntl_data_svm_han_2016, ntl_data_svm_nagi_2010, ntl_1_R2}. Artificial neural networks, known for their capability to model complex nonlinear patterns, have also been widely applied in NTL detection tasks \cite{ntl_data_ann_khan_2022, ntl_data_ann_costa_2013, ntl_data_ann_ford_2014, ntl_data_ann_pereira_2013}. Other prominent techniques include decision trees \cite{ntl_data_svm_tree_kosut_2015}, fuzzy logic systems \cite{ntl_data_fuzzy_blazakis_2020}, and the optimum path forest classifier, a graph-based approach that has demonstrated competitive performance across multiple studies \cite{ntl_data_opf_trevizan_2015, ntl_data_opf_ramos_2018}.

In recent years, advanced deep learning models have also emerged in the domain of NTL detection. A combination of a convolutional neural network (CNN) and a long short-term memory (LSTM) network was proposed in \cite{ntl_data_cnn_lstm_hasan_2019}, while a wide and deep CNN architecture was introduced in \cite{ntl_dl_zheng_2018} to differentiate between periodic and non-periodic electricity usage behaviors. Other approaches include the integration of multi-layer perceptrons with gated recurrent units (GRUs) \cite{ntl_data_gru_kabir_2021}, and the application of GoogLeNet to extract latent features from two-dimensional stacked weekly data \cite{ntl_data_googlenet_shehzad_2021}. In \cite{ntl_data_vgg16_khan_2020}, the VGG-16 network was combined with a firefly algorithm-based XGBoost classifier to enhance anomaly detection. Additional efforts have incorporated dimensionality reduction and image encoding techniques, such as principal component analysis and Gramian angular fields, in conjunction with ResNet architectures \cite{chen_2023}, as well as a combination of LSTM and a Bat-Based RUSBoost ensemble method \cite{adil_2020}.

Unsupervised methods have also been explored, offering the advantage of not requiring labeled datasets with known instances of fraudulent behavior. Although these techniques often demonstrate lower performance compared to supervised approaches, they remain particularly valuable in practical settings where labeled data is limited or unavailable. For example, \cite{ntl_data_unsupervised_chen_2015} introduced a method based on fuzzy Petri nets and fractional-order self-synchronization error to detect both NTLs and power outages. Game-theoretic models have also been proposed, simulating strategic interactions between consumers and utilities through both non-cooperative and cooperative frameworks \cite{ntl_data_unsupervised_lin_2014, ntl_data_unsupervised_zhan_2016}. Another relevant category includes expert systems, which encode domain knowledge into explicit rules. A notable example is the rule-based system presented in \cite{ntl_data_knowledge_base_guerrero_2014}, which utilized 177 handcrafted rules derived from the expertise of field inspectors.

Despite the growing deployment of SMs, a significant portion of electricity markets still lacks access to high-resolution consumption data. In such contexts, alternative methods have been developed based on coarse-grained measurements obtained from traditional electromechanical meters, typically recorded at monthly or even longer intervals. For example, \cite{non_sm_1} employs C-means-based fuzzy clustering to group consumers with anomalous usage patterns. In \cite{non_sm_2}, a combination of five algorithms based on the Pearson correlation coefficient, Bayesian networks, and decision tree-based techniques is proposed. Similarly, \cite{non_sm_3} applies an SVM to monthly consumption data, while \cite{non_sm_4} evaluates several classifiers, including Bayesian classifiers, K-nearest neighbors, decision trees, artificial neural networks, and SVMs. Lastly, \cite{non_sm_5} introduces a Generalized Rule Induction framework for mining association rules, which is paired with a binary Quest decision tree to enhance classification accuracy.

\subsection{Network-Oriented Methods}

Besides energy consumption measurements, network-oriented methods further utilize network data, such as topology and measurements from remote terminal units (RTUs) and observer meters, i.e., meters on the secondary side of the medium-voltage/low-voltage transformer. These techniques involve power flow analysis, state estimation frameworks, and sensor placement strategies to uncover discrepancies between expected and observed measurements \cite{messinis2018review}.

In power flow methods, NTLs are calculated with respect to the TLs and total network losses \cite{ntl_network_power_flow_sahoo_2015, ntl_network_power_flow_nikovski_2013}. However, estimating TLs requires knowledge of the network topology and cable impedances, which might not be readily available. For example, in \cite{ntl_network_power_flow_shah_2020}, an algorithm based on a modified version of the Hamming code is proposed to calculate cable impedances, estimate the TLs, and eventually NTLs. Similarly, in \cite{ntl_network_power_flow_tariq_2018}, stochastic Petri nets and singular value decomposition are used for detecting NTLs in microgrids by estimating the line resistance connected to each consumer. In \cite{ntl_network_power_flow_kadurek_2010}, voltage sensitivity analysis is performed and the estimated voltages from power flow analysis are compared to measured voltages to detect energy thieves.

Furthermore, several approaches leverage state estimation to enhance grid observability and detect fraudulent end-users. Notably, studies such as \cite{ntl_network_state_estimation_lijuan_2011, ntl_network_state_estimation_luan_2015, ntl_network_state_estimation_yuan_2012} employ the weighted least squares method to estimate the loading conditions of medium- and low-voltage transformers using three-phase voltage, current, active, and reactive power measurements. Discrepancies between measured and estimated values are interpreted as potential indicators of NTLs. In \cite{ntl_network_state_estimation_salinas_2016}, a privacy-preserving energy theft detection framework is introduced, which relies on decomposing a Kalman filter-based state estimator. Furthermore, \cite{ntl_network_state_estimation_liu_2013} applies graph theory to enhance detection sensitivity by recursively partitioning the distribution network into subsystems. State estimation is performed at each stage to localize anomalies, ultimately narrowing down NTL detection to the bus level.

Another line of research proposes the use of dedicated sensors for the detection and localization of NTLs. In this context, sensor placement algorithms aim to determine the optimal number and positioning of sensors within the grid to ensure effective NTL detection while minimizing deployment costs \cite{ntl_network_sensor_chen_2013, ntl_network_sensor_zhou_2015, ntl_network_sensor_silva_2016, ntl_network_sensor_xiao_2013}. Fraud can be identified by comparing the measurements from these sensors with those recorded by SMs located downstream. A significant discrepancy between the two indicates a high probability of NTLs and can be used to estimate the magnitude and origin of the losses.

\subsection{Hybrid Methods}

Hybrid methods adopt a combination of data- and network-oriented approaches. In \cite{ntl_hybrid_jokar_2016} and \cite{ntl_hybrid_jindal_2016}, hybrid frameworks integrate SVMs and decision tree classifiers with data from observer meters. Initially, the mismatch from observer meters is calculated. If a significant mismatch is observed, ML models are employed to classify customers as either fraudulent or legitimate. The approach in \cite{ntl_hybrid_qi_2022} incorporates SM data, wavelet-based feature extraction, fuzzy c-means clustering, and additional observer meter readings to improve the detection of electricity theft. In \cite{ntl_hybrid_guo_2014}, a method that combines measurements from feeder RTUs with clustering techniques and SVMs is presented to detect SM cyber tampering. Finally, in \cite{ntl_messinis_tsg_2019}, three modules are combined for NTLs detection. The first one uses endogenous features extracted from SM data to train an SVM for fraud detection. The second module calculates the voltage self-sensitivities from SM measurements and compares them to their theoretical values extracted from the network topology and power flow analysis. Finally, the third module solves an optimization problem aiming to minimize losses for detecting the location, extent, and initiation time of NTL per consumer.

Due to the prevalence of data-oriented methods and their advantage of not requiring network topology information, which is often unavailable, or additional investments in observer meters, this study focuses on such approaches.

\subsection{Explainability in NTL Detection}

Recent advancements in NTL detection have increasingly emphasized the importance of explainable artificial intelligence (XAI) to ensure model transparency and trust in real-world applications. Traditional black-box models, although accurate, often fall short in providing actionable insights to utility companies, making explainability a crucial factor in the adoption of ML solutions for NTL detection.

Several studies have proposed methods to improve both the interpretability and effectiveness of NTL detection systems. For instance, knowledge-based segmentation has been integrated into detection frameworks to enhance both accuracy and stakeholder interpretability, allowing utilities to focus on specific types of NTL and obtain clearer justifications for flagged cases~\cite{calvo2020knowledge}. In a related effort, incorporating explainable AI into existing NTL systems has been shown to bridge gaps between domain experts and data scientists, improving overall system performance and collaboration across teams~\cite{coma2024case}.

A human-in-the-loop approach has also been successfully implemented to improve model interpretability and adaptability by combining stakeholder knowledge with explanation based feedback during training~\cite{coma2021human}. Furthermore, regression-based systems augmented with Shapley value explanations have provided a viable alternative to classification models, enhancing transparency while retaining detection performance~\cite{coma2022non}.

Overall, these studies highlight a growing consensus that integrating explainability into NTL detection not only improves trust and interpretability but also supports better operational decisions in utility management.

While these contributions have significantly advanced the field, most prior work assumes access to fine-grained SM data or focuses narrowly on consumption metrics alone. Conversely, our study broadens the scope of input data by incorporating not only consumption readings from traditional meters, which may be available on a monthly or even sparser basis, but also auxiliary operational information such as customer representation records and service request histories.
This multi-source integration enables a more comprehensive understanding of consumer behavior and improves the model ability to detect subtle patterns indicative of fraud or anomalies. Our approach is applied to a real-world use case in Greece, where SM penetration remains limited, making traditional infrastructure and contextual data critical for effective NTL detection. In such settings, explainability becomes particularly valuable, as utility experts require transparent and interpretable predictions to support inspection decisions when only coarse-grained consumption information is available.

\section{Dataset} \label{sec:dataset}

This section provides an in-depth description of the real-world dataset used in the NTL detection framework. It includes the origin and structure of the raw data, the preprocessing steps required to harmonize heterogeneous sources, and the multi-stage feature engineering strategy that underpins our modeling pipeline. The dataset serves as the foundation for the development of the ML models and also supports the integration of explainability tools.

\subsection{Raw Data Overview}
The dataset used in this work was obtained from the Hellenic Electricity Distribution Network Operator (HEDNO), which manages the energy distribution network in Greece. It contains anonymized, longitudinal records capturing energy consumption patterns, customer service interactions, infrastructure metadata, and confirmed cases of electricity theft. The dataset reflects the realities of traditional energy distribution systems that rely primarily on non-smart metering infrastructure.

Unlike smart grid environments, where high-frequency, real-time readings are available, this dataset is based on monthly to quarterly meter readings, significantly increasing the modeling challenge, as it requires detecting fraudulent behavior from coarse-grained and often sparse data.

The raw dataset is structured into five interrelated tables, with each record linked through the shared identifiers of supply number and customer succession. Together, these fields uniquely identify an energy account for a specific installation and customer time window.

\begin{enumerate}
    \item The \textbf{Records Table} defines the physical and administrative properties of each electricity supply installation. It includes (anonymized) spatial data (longitude, latitude), usage classification (residential, agricultural, commercial), contractual capacity limits, and whether the installation is metered or telemetered. These characteristics provide essential contextual information about the environment in which energy is consumed.
    \item The \textbf{Consumption Table} logs individual electricity usage entries per customer. Each record includes the metering point, the amount of energy consumed in kilowatt-hours, the billing rate, and the timestamp of measurement. The nature and frequency of these records vary significantly across consumers, adding both realism and complexity to the detection problem.
    \item The \textbf{Representations Table} contains detailed records of customer identity and ownership over time. In the Greek energy system, supply points can change hands due to leasing, sale, or administrative adjustments. This table enabled the systematic tracking of the transitions between different suppliers and the associated time periods.
    \item The \textbf{Requests Table} provides insight into the administrative behavior of users. It contains thousands of service-related entries such as disconnection requests, reconnections, and changes in legal representation. These operations may signal attempts to evade detection or delay inspections, and thus provide a rich source of features for fraud detection.
    \item Finally, the \textbf{PowerThefts Table} includes confirmed NTL cases, identified through physical inspection or forensic audits. Each entry contains the detection date, estimated unregistered energy, and method of fraud identification.
\end{enumerate}

\begin{figure*}[t!]
    \centering        
    \includegraphics[width=1.5\columnwidth]{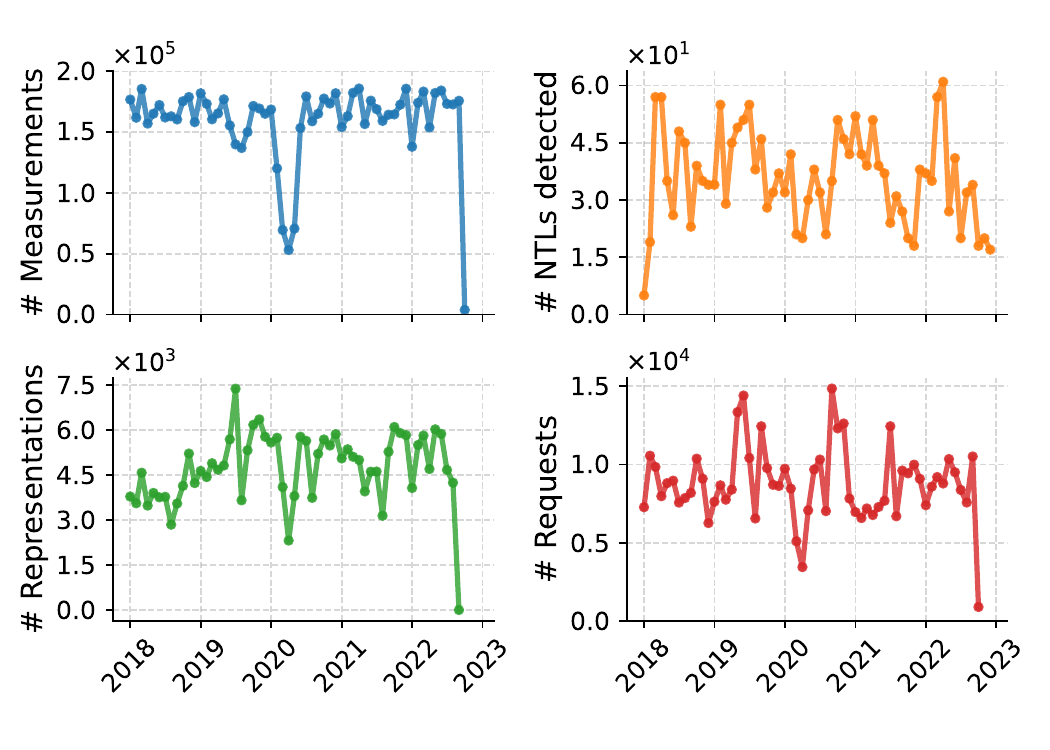}
    \caption{Monthly distribution of entries for different tables.}
    \label{fig:monthly_distros}
\end{figure*}

This diverse collection of data enables a multi-dimensional approach to NTL detection, where statistical anomalies in consumption can be cross-referenced with behavioral and administrative irregularities. Fig.~\ref{fig:monthly_distros} shows the monthly distribution of entries for each of the four main tables: consumption records, confirmed thefts, representations, and service requests. Generally, we do not observe any significant irregularities throughout the time. The only noticeable drop occurs across all tables during the years 2020–2021. This decline is likely associated with the COVID-19 pandemic, which may have reduced physical inspections, slowed down customer services, and delayed meter readings.

\subsection{Data Preprocessing}

Before model training, extensive data preprocessing was necessary to unify and clean the dataset. First, invalid or logically inconsistent records were removed, such as consumption entries dated after a known disconnection, or confirmed NTLs without corresponding usage data.

A crucial step involved resolving data sparsity. In many cases, readings were missing for several months or even years. Rather than impute these values, we designed features that explicitly measure such irregularities, preserving the signal of potential concealment behavior. For example, unusually long gaps between readings or an abundance of zero kWh records may suggest tampering or unreported usage.

Another key preprocessing step involved defining unique identification codes. We chose the account identifier and successor pair as the unique code of each customer.

The objective of the downstream ML task is customer-level classification. Accordingly, customers are separated into training and testing sets using their unique identifiers, ensuring that the model is always evaluated on previously unseen customers. Furthermore, all predictive features are constructed exclusively from information available prior to the corresponding theft detection date, thereby reflecting the intended operational scenario of identifying suspicious customers based on their historical consumption and operational characteristics while preventing temporal information leakage.

The final dataset includes 700,519 unique consumer instances, each represented as a single row with 88 engineered features and one binary target column (target = 1 for confirmed NTL, 0 otherwise). Among these instances, 1,552 are labeled as NTL-positive, corresponding to an extreme class imbalance of approximately 1:450 (or 0.22\% vs. 99.78\%). This imbalance reflects real-world conditions and presents a significant challenge for standard classifiers, requiring both algorithmic adaptations and careful evaluation metrics, which are discussed later in the paper. The full list of features along with the implementation code used in this work is available online\footnote{\url{https://github.com/nikopavl4/NTL-Detection}}.

\subsection{Feature Engineering}
\begin{table*}[t!]
\caption{Mathematical Operators and Representative Features}
\label{tab:feature_examples}
\begin{adjustbox}{width=0.9\textwidth,center}
\begin{tabular}{ccc}
\hline
\textbf{Operation} & \textbf{Feature Example}            & \textbf{Interpretation}        \\ \hline
COUNT()            & COUNT(consumptions)                 & Total number of meter readings \\
MEAN()             & MEAN(consumptions.CSS\_MS\_HS\_USE) & Average kWh consumption        \\
MAX()              & MAX(consumptions.CSS\_MS\_HS\_USE)  & Highest kWh value recorded     \\
MIN()              & MIN(consumptions.CSS\_MS\_HS\_USE)  & Lowest kWh value               \\
STD()              & STD(consumptions.CSS\_MS\_HS\_USE)  & Consumption volatility         \\
SKEW()         & SKEW(consumptions.CSS\_MS\_HS\_USE)         & Asymmetry in consumption pattern            \\
SUM()              & SUM(consumptions.CSS\_MS\_HS\_USE)  & Total energy consumed          \\
NUM\_UNIQUE()  & NUM\_UNIQUE(requests.REQUEST\_TYPE)         & Count of unique service request types       \\
MODE()         & MODE(consumptions.MONTH(MEASUREMENT\_DATE)) & Most frequent month of consumption readings \\
Temporal Delta & max\_measurement\_interval\_in\_days        & Longest gap between consecutive readings    \\
Custom Indicator   & number\_of\_zeros                   & Number of zero-kWh readings    \\ \hline
\end{tabular}
\end{adjustbox}
\end{table*}
\begin{table*}[hb!]
\caption{Feature Categories Overview}
\label{tab:feature_categories}
\begin{adjustbox}{width=0.9\textwidth,center}
\begin{tabular}{cc}
\hline
\textbf{Feature Category}    & \textbf{Purpose}                                                                       \\ \hline
Consumption-based Features   & Capture typical usage behavior, detect outliers or abnormal consumption patterns       \\
Temporal Activity Metrics    & Reveal irregular readings, hidden theft periods                                        \\
Operational Request Features & Identify suspicious or frequent utility interactions                                   \\
Representation Features      & Trace user transitions and ownership manipulation                                      \\
Contractual Metadata         & Describe fixed attributes like use category, power contract, or telemetry availability \\
Categorical One-Hot Encodings & Preserve dominant service patterns without expanding dimensionality uncontrollably \\ \hline
\end{tabular}
\end{adjustbox}
\end{table*}
To enable robust and explainable ML, we constructed a rich set of features derived from all available tables. Our guiding principles were:

\begin{itemize}
    \item \textbf{Semantic Interpretability}: Each feature should be meaningful to domain experts, allowing future integration into human-in-the-loop decision systems.
    \item \textbf{Temporal Robustness}: Features should be stable under irregular sampling frequencies and resilient to missing intervals.
    \item \textbf{Behavioral Diversity}: The features should capture not only consumption but also customer behavior, service interactions, and contractual anomalies.
\end{itemize}

The mathematical operations used to engineer features include standard statistical aggregations (mean, max, min, std, skewness), counting and uniqueness functions, modal estimations (mode), and custom time-based deltas.

Table~\ref{tab:feature_examples} summarizes key operations and representative features used. Each feature was grouped into a domain-specific category to promote interpretability and modular design, as shown in Table~\ref{tab:feature_categories}. This feature architecture captures both steady and transient behaviors, allowing the model to reason about long-term trends (e.g., cumulative consumption) and short-term anomalies (e.g., sudden representation changes).

\begin{figure*}[t!]
    \centering        
    \includegraphics[width=.8\textwidth]{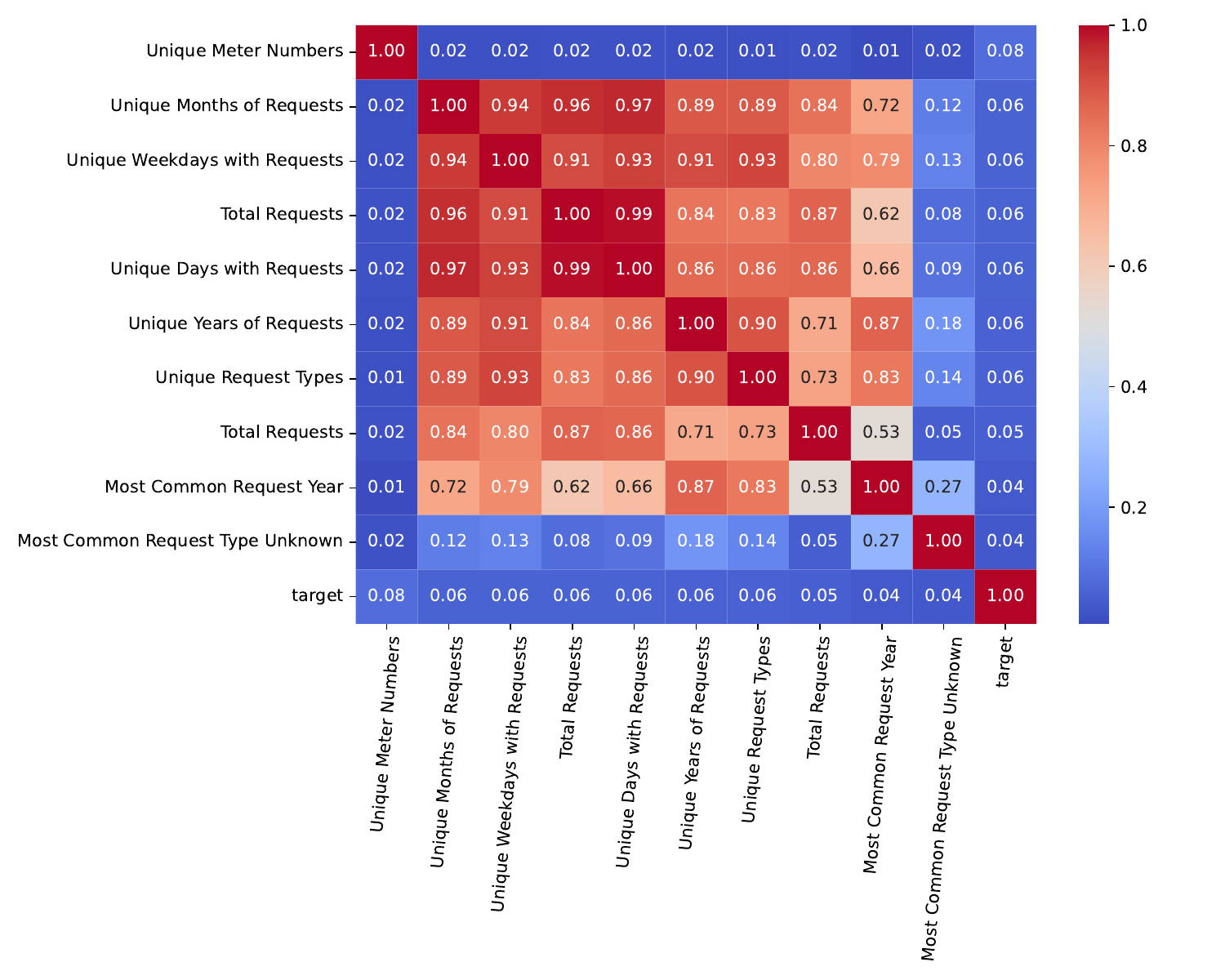}
    \caption{Top 10 features with highest correlation with the target variable.}
    \label{fig:corr_matrix}
\end{figure*}

Figure~\ref{fig:corr_matrix} presents a correlation heatmap between selected numerical features (the ones with the highest correlation) and the NTL target variable. As expected, most features show only weak or moderate linear relationships with the target. This confirms that electricity theft does not typically manifest through single, strongly predictive indicators. Nonetheless, features related to request activity and representation changes exhibit relatively higher correlation compared to others, suggesting that behavioral and administrative patterns may carry useful signals for identifying suspicious cases.

\begin{figure*}[!t]
    \centering
    \begin{subfigure}[b]{0.45\textwidth}
        \includegraphics[width=\textwidth]{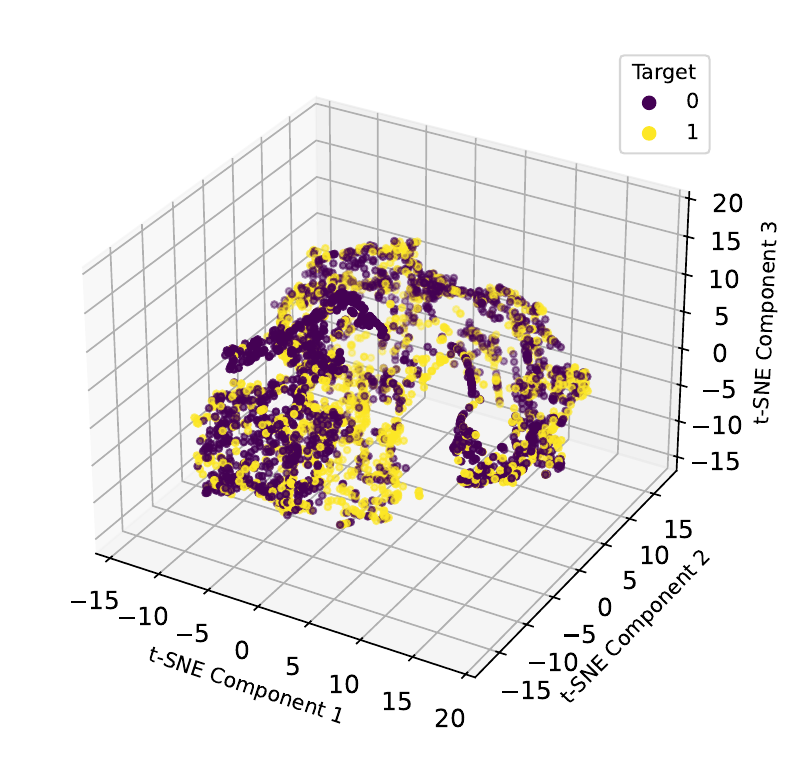}
        \caption{t-SNE projection of the feature space}
        \label{fig:tsne}
    \end{subfigure}
    \hfill
    \begin{subfigure}[b]{0.45\textwidth}
        \includegraphics[width=\textwidth]{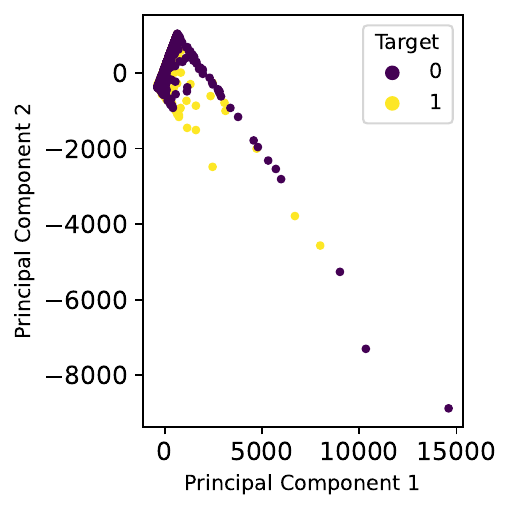}
        \caption{PCA projection of the feature space}
        \label{fig:pca}
    \end{subfigure}
    \caption{Dimensionality reduction projections using (a) t-SNE and (b) PCA.}
    \label{fig:dimensionality_reduction}
\end{figure*}

To further showcase the challenging nature of the problem, we visualise in Figure~\ref{fig:dimensionality_reduction} two visualizations of the dataset (using only a subset of non-NTLs for better visualisation) using dimensionality reduction techniques. Note that for the rest of the paper, we use the term non-NTL to refer to NTL-negative class, i.e., regular users. In Figure~\ref{fig:tsne}, we apply t-distributed Stochastic Neighbor Embedding (t-SNE) to project the high-dimensional feature space into three dimensions. In Figure~\ref{fig:pca}, we use Principal Component Analysis (PCA) for the same purpose, but we project into two dimensions. In both cases, the axes represent abstract components derived from the original features: for t-SNE, they reflect how similar data points are to each other in the original space, preserving local relationships; for PCA, they represent the directions of maximum variance (principal components) in the data. The figures clearly show that the two classes are heavily mixed, with NTL instances scattered throughout dense regions of non-NTL cases. There are no clear clusters or separable boundaries, which highlights the complexity of the detection task and supports the use of nonlinear models. In addition to the lack of clear boundaries, the dataset is also highly imbalanced, with non-NTL cases outnumbering NTL instances. Thus, the combination of class imbalance and heavy mixing, makes the classification task particularly challenging. As a result, we expect that ML models may achieve only modest predictive accuracy, especially in terms of F1-score.

\section{Methodology} \label{sec:methodology}

\begin{figure}[!tbp]
    \centering        
    \includegraphics[width=0.9\columnwidth]{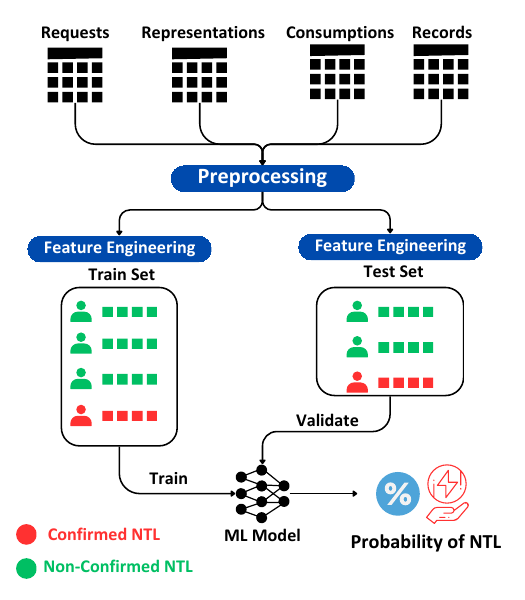}
    \caption{The proposed ML Pipeline}
    \label{fig:ml_pipeline}
\end{figure}

This Section describes the full experimental pipeline adopted for the detection and interpretation of NTLs in power distribution systems. Specifically, the Section includes a detailed description of the predictive models used, the metrics employed to evaluate their performance, and the explainability methods integrated to understand model predictions. Figure~\ref{fig:ml_pipeline} shows the proposed ML pipeline, including data preprocessing, feature engineering and ML model training and inference. 

\subsection{Machine Learning Models}

To investigate the ability of ML algorithms to detect NTLs from traditional metering data, we evaluated a diverse range of models, including linear classifiers, decision-tree-based ensembles, gradient boosting algorithms and a deep learning architecture method on the Transformers architecture. This variety ensures that we capture both low-complexity, interpretable models and high-capacity, non-linear learners that may uncover subtle fraud-related patterns.

\begin{itemize}
    \item \textbf{Multinomial Naive Bayes (MNB)}: A baseline probabilistic classifier that assumes independence among features. While its assumptions are rarely met in practice, MNB offers a useful reference point due to its simplicity and speed.

    \item \textbf{Logistic Regression (LR)}: A linear classifier that estimates the probability of the positive class using the sigmoid function. It is robust to overfitting in high-dimensional settings when regularization is applied and serves as a transparent baseline model. The classifier was implemented using the default \texttt{scikit-learn} configuration with $\ell_2$ regularization (\texttt{penalty='l2'}), inverse regularization strength \texttt{C=1.0}, the \texttt{lbfgs} optimizer, a maximum of \texttt{100} iterations, and \texttt{random\_state=0} to ensure reproducibility.

    \item \textbf{Decision Trees (DT)}: Tree-based classifiers that split the input space into recursive regions based on feature thresholds. Their main strength lies in interpretability, as the decision path can be directly examined.

    \item \textbf{Random Forest (RF)}: An ensemble of decision trees trained on bootstrapped subsets of the training data and random feature selections. RF improves generalization over single decision trees by reducing variance.

    \item \textbf{XGBoost (XGB)}: A powerful and efficient implementation of gradient boosted decision trees. It builds trees sequentially, optimizing an additive objective function that includes both a training loss and regularization terms to prevent overfitting.

    \item \textbf{CatBoost (CB)}: A gradient boosting framework developed for categorical data, which uses ordered boosting and target statistics. It effectively handles categorical variables without requiring extensive preprocessing.

    \item \textbf{FT-Transformer (FTT)}: A Transformer based deep learning architecture~\cite{gorishniy2021revisiting} specifically adapted for tabular data. The FT-Transformer model applied in this study follows the architecture described below.
    Unlike the classical machine learning models, the FT-Transformer does not have a universally accepted default architecture for tabular learning, and its performance is highly dependent on architectural design choices. Therefore, Bayesian Optimization using the Tree-structured Parzen Estimator (TPE) algorithm implemented via the Optuna library~\cite{optuna_2019} was employed to identify an appropriate configuration for the considered dataset.
    First, categorical features are transformed into dense representations using learnable embeddings of dimension $d_{\text{token}} = 32$, while numerical features undergo a learned linear projection into the same embedding space. Then, token mixing is performed through self-attention mechanisms, where the feature embeddings are processed by $n_{\text{blocks}} = 5$ Transformer block (TB) comprising multi-head attention and feed-forward layers. This way, the model captures both intra-feature and inter-feature dependencies. To address the lack of inherent ordering in tabular datasets, stochastic positional dropout is employed instead of fixed positional encodings, improving generalization. Moreover, residual connections and layer normalization are incorporated within each block to stabilize training and preserve gradient flow. Finally, the output representations are aggregated and passed through a multilayer perceptron (MLP) to generate class probabilities. The model is optimized over 40 epochs using a batch size of 256 and a learning rate of $1 \times 10^{-3}$. The hidden dimension of the feed-forward layers is set to 64, and the model produces $d_{\text{out}} = 2$ output classes, corresponding to the binary classification task considered in this work.
    
    Formally, given a batch of numerical features $\mathbf{X}_{\text{num}} \in \mathbb{R}^{B \times n}$ and categorical features $\mathbf{X}_{\text{cat}} \in \mathbb{N}^{B \times m}$, where $B$ is the batch size, the model learns:
    
    \begin{equation}
        \hat{y} = \text{MLP} \left( \text{Pool} \left( \text{TB} \left( \text{Embed}(\mathbf{X}_{\text{num}}, \mathbf{X}_{\text{cat}}) \right) \right) \right),
    \end{equation}
    
where $\text{Embed}$ projects all input features to the token space, and $\text{TB}$ consists of stacked self-attention layers. This architecture is particularly suited for mixed-type tabular data and allows deep representation learning while remaining explainable.
\end{itemize}

Given the highly imbalanced nature of the dataset as well as the objective of the problem, no explicit imbalance mitigation strategy was applied during training. Notably, the negative class consists of consumers that have not been confirmed as NTLs rather than verified non-NTL cases. Consequently, it is likely that a number of undetected NTL cases remain within the negative class, making the generation of synthetic minority samples potentially misleading. Instead, we focused our evaluation on ranking-based metrics such as Lift and Demotion, which are considerably less affected by class imbalance and better reflect the operational objective of prioritizing field inspections.

All models were implemented using Python, with \texttt{scikit learn} for traditional ML algorithms, \texttt{xgboost} and \texttt{catboost} for gradient boosting, and \texttt{rtdl} for FT-Transformer. All models, except for the FT-Transformer, were trained using the default hyperparameter configurations provided by their respective libraries. All experiments were conducted on a workstation equipped with Ubuntu 22.04, 64 GB of RAM, an Intel Xeon 4210R CPU, and an NVIDIA RTX A6000 GPU. To ensure the robustness and reliability of the results, we adopted a 10-fold cross-validation strategy throughout the evaluation process.

\subsection{Accuracy Metrics}

To ensure comprehensive evaluation of classifier performance under strong class imbalance, we employed a combination of standard classification metrics and rank-based prioritization metrics. In this context, \textit{True Positives} (TP) refer to NTL cases that are correctly identified by the model, while \textit{False Positives} (FP) represent non-NTL cases that are incorrectly flagged as NTLs. Conversely, \textit{True Negatives} (TN) correspond to non-NTL cases that are correctly classified as such, and \textit{False Negatives} (FN) are NTL cases that the model fails to detect.

\begin{itemize}
    \item \textbf{Accuracy}:
    \begin{equation}
        Accuracy = \frac{TP + TN}{TP + TN + FP + FN}
    \end{equation}
    While intuitive, accuracy is less informative in imbalanced settings as it can be dominated by the majority class.

    \item \textbf{Precision}:
    \begin{equation}
        Precision = \frac{TP}{TP + FP}
    \end{equation}
    Precision measures the fraction of predicted positives that are actually NTL cases. High precision reduces false alarms, which is critical in operational environments with limited inspection resources.

    \item \textbf{Recall}:
    \begin{equation}
        Recall = \frac{TP}{TP + FN}
    \end{equation}
    Recall indicates how many of the actual NTL cases the model is able to recover. A model with low recall may miss suspicious customers entirely.

    \item \textbf{F1 Score}:
    \begin{equation}
        F1 = 2 \times \frac{Precision \cdot Recall}{Precision + Recall}
    \end{equation}
    F1 balances precision and recall, and is particularly useful when both false positives and false negatives are costly.

    \item \textbf{AUC-ROC}: Measures the area under the Receiver Operating Characteristic curve, capturing the trade-off between true positive and false positive rates across thresholds. It is threshold-independent and suited for imbalanced binary classification.

    \item \textbf{Lift Score}:
    \begin{equation}
        Lift = \frac{1}{n} \sum_{i \in \text{topIndices}} \mathbb{1}(y_i = 1)
    \end{equation}
    
    The Lift score measures the proportion of confirmed NTL customers among the top $n$ customers with the highest predicted probability of being associated with an NTL. Specifically, the numerator corresponds to the number of confirmed NTL customers within the selected top-ranked group, while the denominator is the total number of selected customers ($n$). In our experiments, $n$ is expressed as a percentage of the number of NTL cases in each test fold (e.g., Lift@10\% considers as many top-ranked customers as 10\% of the NTL cases). The reported Lift values correspond to the mean and standard deviation across multiple experimental runs.
    
    \item \textbf{Demotion Score}:
    \begin{equation}
        Demotion = \frac{1}{n} \sum_{i \in \text{bottomIndices}} \mathbb{1}(y_i = 0)
    \end{equation}
    
    The Demotion score measures the proportion of confirmed non-NTL customers among the bottom $n$ customers with the lowest predicted probability of being associated with an NTL. Similarly, the numerator corresponds to the number of confirmed non-NTL customers within the selected bottom-ranked group, while the denominator is the total number of selected customers ($n$). This metric evaluates the model's ability to correctly identify low-risk customers, thereby reducing unnecessary field inspections.
\end{itemize}

In this work, Lift and Demotion scores are evaluated at multiple percentiles (10\%, 20\%, \ldots, 100\%) with respect to the number of NTLs in the dataset. That is, each percentile corresponds to a fraction of the total number of NTL cases, allowing us to assess how the model’s prioritization quality varies as we consider larger or smaller subsets of the ranked predictions. For clarity, when we report Lift1, this refers to the Lift score computed when the number of top-ranked customers equals 10\% of the number of NTL cases; similarly, Lift2 corresponds to 20\%, and so on. All results were averaged using stratified 10-fold cross-validation.

\subsection{Explainability Metrics}

Given the real-world impact of false positives and the operational burden of fraud inspections, explainability is a very crucial aspect of the challenge. Two post hoc explainability methods have been applied to understand model predictions and assess feature influence: SHAP values and permutation importance.

\subsubsection{SHAP Values (SHapley Additive exPlanations)}

SHAP values~\cite{lundberg2017unified} allocate credit to each input feature based on their contribution to a prediction. They are grounded in Shapley values from cooperative game theory and satisfy desirable properties such as consistency and additivity. For a prediction $f(\mathbf{x})$, the SHAP value for feature $i$ is computed as:

\begin{align}
    \phi_i =\ & \sum_{S \subseteq N \setminus \{i\}} \frac{|S|! (|N| - |S| - 1)!}{|N|!} \left[ f(S \cup \{i\}) - f(S) \right]
\end{align}
where $N$ is the set of input features to the ML model (in our case 88), $i$ is a specific feature, $S$ represents any subset of features not containing $i$, and $f(S)$ is the model output when only the features in $S$ are present.

This value represents the average marginal contribution of feature $i$ across all possible feature subsets $S$. SHAP values allow both global feature importance analysis and local explanation of individual predictions.

\subsubsection{Permutation Importance}

This technique~\cite{altmann2010permutation} assesses how model performance degrades when feature values are randomly permuted, thereby breaking the relationship between the feature and the target. Let $f$ be a trained model and $\mathcal{L}$ a loss function. The importance of feature $j$ is defined as:

\begin{equation}
    \text{Importance}_j = \mathbb{E}\left[\mathcal{L}(f, X_{\text{perm}(j)}, y) - \mathcal{L}(f, X, y)\right]
\end{equation}
where $X_{\text{perm}(j)}$ denotes the dataset with column $j$ permuted. Features that cause larger performance drops are considered more important.

\section{Results} \label{sec:results}

In this section, the results of the experimental evaluation are presented and analyzed. The study focuses both on the predictive performance of the selected ML models and on their explainability through post hoc explainability tools. First the classification metrics used to evaluate model performance under strong class imbalance (99.78\% vs. 0.22\%) are reported. Then the findings related to explainability methods are discussed, highlighting the insights obtained from the SHAP value analysis and permutation feature importance for the most accurate models.

\subsection{Predictive Accuracy}

\begin{table*}[t!]
\caption{Predictive performance of ML models on the NTLs dataset. Standard deviations are denoted by \(\pm\). The top-performing model for each metric is denoted with bold, while the second best is underlined. For all metrics, higher values indicate better predictive accuracy.}
\label{tab:results}
\begin{adjustbox}{max width=\textwidth}
\centering
\begin{tabular}{l|c|c|c|c|c|c|c}
\hline
Model & \textit{Accuracy} & \textit{Precision} & \textit{Recall} & \textit{F1} & \textit{AUC-ROC} & \textit{Lift1} & \textit{Demotion1} \\
\hline
MNB & \(0.9977 \pm 7.76 \times 10^{-5}\) & \(0.0250 \pm 0.05\) & \(0.0006 \pm 1.28\times10^{-3}\) & \(0.0013 \pm 2.51\times10^{-3}\) & \(0.8138 \pm 0.01\) & \(0.0258 \pm 0.02\) & \(1 \pm 0\) \\
LR & \(0.9978 \pm 1.60 \times 10^{-5}\) & \(0.1533 \pm 0.23\) & \(0.0026 \pm 3.75\times10^{-3}\) & \(0.0051 \pm 7.38\times10^{-3}\) & \(0.8671 \pm 0.01\)  & \(0.2065 \pm 0.10\) & \(1 \pm 0\) \\
DT & \(0.9952 \pm 1.35\times10^{-4}\) & \(0.0653 \pm 0.01\) & \(\textbf{0.0863} \pm 8.22\times10^{-3}\) & \(0.0743 \pm 6.68\times10^{-3}\) & \(0.5418 \pm 0.02\)  & \(0.0581 \pm 0.02\) & \(1 \pm 0\) \\
RF & \(\underline{0.9978} \pm 5.71 \times 10^{-6}\) & \(\textbf{1.0000} \pm 0.00\) & \(0.0090 \pm 1.30\times10^{-3}\) & \(0.0179 \pm 2.55\times10^{-3}\) & \(0.7961 \pm 0.01\) & \(0.5161 \pm 0.08\) & \(1 \pm 0\) \\
XGB & \(0.9978 \pm 2.88 \times 10^{-5}\) & \(0.5883 \pm 0.08\) & \(0.0406 \pm 8.55\times10^{-3}\) & \(\underline{0.0758} \pm 0.01\) & \(\underline{0.8937} \pm 0.01\) & \(0.5097 \pm 0.09\) & \(1 \pm 0\) \\
CB & \(\textbf{0.9979} \pm 1.95 \times 10^{-5}\) & \(\underline{0.7208} \pm 0.07\) & \(\underline{0.0483} \pm 9.32\times10^{-3}\) & \(\textbf{0.0901} \pm 0.01\) & \(\textbf{0.8939} \pm 0.01\) & \(\textbf{0.6065} \pm 0.07\) & \(1 \pm 0\) \\
FTT & \(0.9978 \pm 3.72 \times 10^{-5}\) & \(0.695 \pm 0.28\) & \(0.03 \pm 15.28\times10^{-3}\) & \(0.06 \pm 0.02\) & \(0.8927 \pm 0.01\) & \(\underline{0.55} \pm 0.09\) & \(1 \pm 0\) \\
\hline
\end{tabular}
\end{adjustbox}
\end{table*}

Table~\ref{tab:results} summarizes the performance of the ML models trained on the full feature set. The evaluation was carried out using 10-fold cross-validation, and the reported values reflect the mean and standard deviation across folds. The considered metrics, i.e., Accuracy, Precision, Recall, F1 score, AUC-ROC, and the rank-based Lift1 and Demotion1 scores provide a comprehensive view of both classification effectiveness and prioritization quality.

From the results, it is evident that ensemble models, especially gradient boosting frameworks, outperform traditional classifiers in identifying NTLs. Among all tested algorithms, the CB model achieves the best overall performance across most metrics. It yields the highest Accuracy (0.9979 $\pm$ 1.95 $\times 10^{-5}$), F1 score (0.0901 $\pm$ 0.01), and AUC-ROC (0.8939 $\pm$ 0.01). Moreover, it also records the best Lift1 score (0.6065 $\pm$ 0.07), indicating that nearly 61\% of the customers in the Lift1 group are confirmed NTL cases. Specifically, out of the 1,552 total NTL samples, the top 10\% corresponds to approximately 155 cases. Among these, 61\% are already identified as NTLs, demonstrating the model effectiveness in prioritizing true positives within a small subset of highest-risk predictions. In practical terms, this implies that a high proportion of inspections would be successful when utilities investigate only a small prioritized subset of their customer base.

The XGB model follows closely, performing particularly well in terms of AUC-ROC but slightly trailing CB in F1 and precision. RF achieves a perfect precision of 1.0, but with a recall of only 0.009, indicating that the model is highly selective, only labeling a very small number of cases as positive. While this approach ensures that nearly all predicted positives are correct, it also means that the model fails to identify the vast majority of true NTL cases, reflecting a bias toward the majority class and limiting its practical utility. LR and DT, although interpretable and computationally efficient, exhibit lower performance, particularly under Recall and Lift, indicating difficulty in capturing the complexity of NTL behaviors.

The FTT performed reasonably well but did not surpass the performance of tree-based ensembles. Although its Accuracy and AUC-ROC and Lift scores were competitive, its F1 score remained below those of CB and XGB. This result highlights both the potential and limitations of deep learning in tabular settings. While FTT is capable of capturing complex interactions through self-attention, it may require more data or additional tuning to outperform gradient boosting models in high-class-imbalance contexts.

All models, including the simplest ones, achieved a perfect demotion score. This indicates that they were able to correctly assign low probability scores to truly non-NTL customers, minimizing the risk of false positives at the bottom end of the ranking. Given the severe class imbalance, where NTL cases make up the 0.2\% of the dataset, this outcome is expected, as models are naturally biased toward the majority class.

\subsection{Explainability Analysis}

To gain deeper insight into how the models make decisions, the feature importance was analyzed using SHAP and Permutation Importance for the two top-performing models regarding F1 and AUC-ROC: XGB and CB. The selected explainability tools allowed to examine the impact of the features on the model predictions.

\begin{figure}[!tbp]
    \centering        
    \includegraphics[width=\columnwidth]{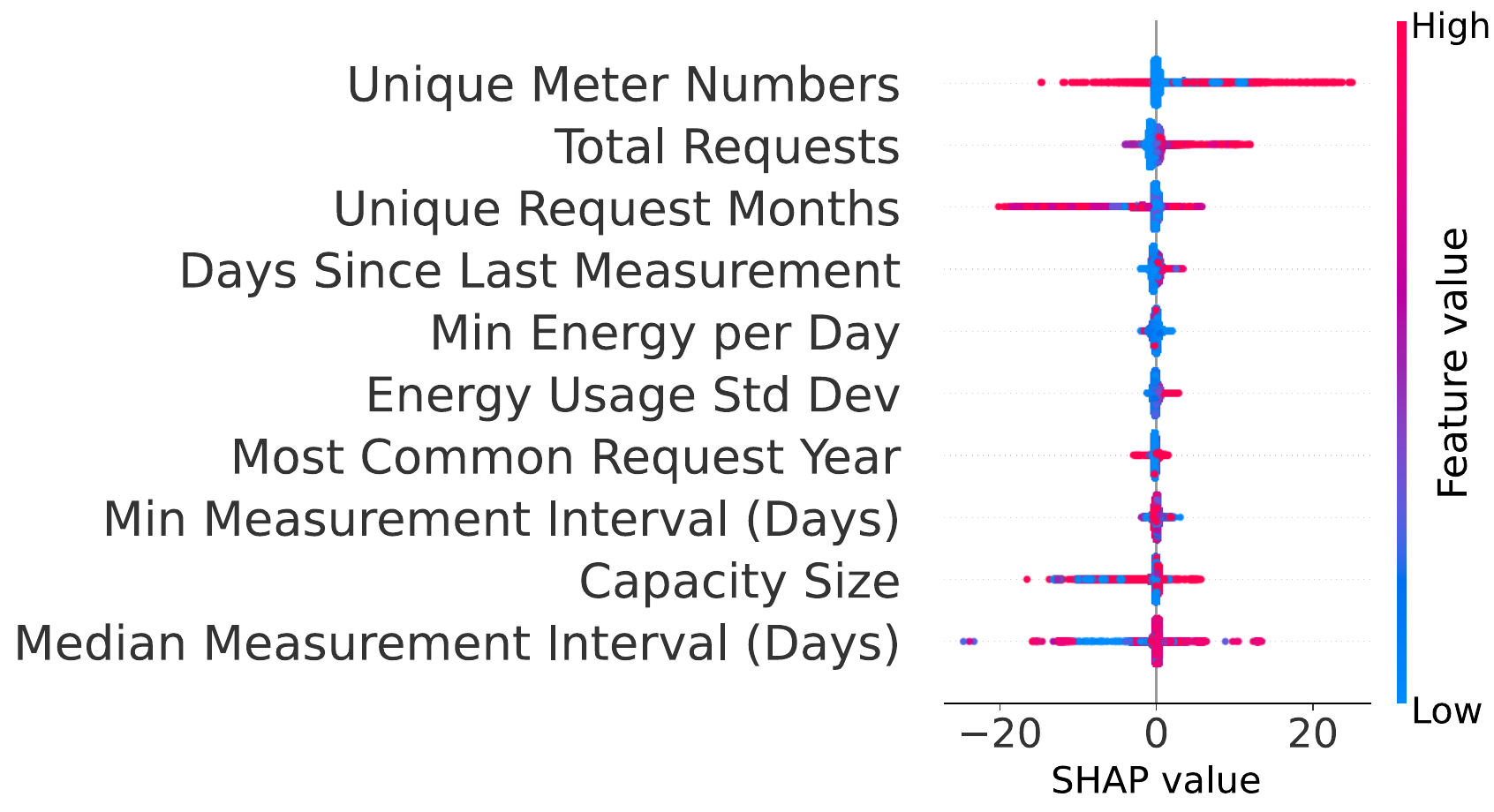}
    \caption{Shapley Values for XGB}
    \label{fig:shap-xgb}
\end{figure}

\begin{figure}[!tbp]
    \centering        
    \includegraphics[width=\columnwidth]{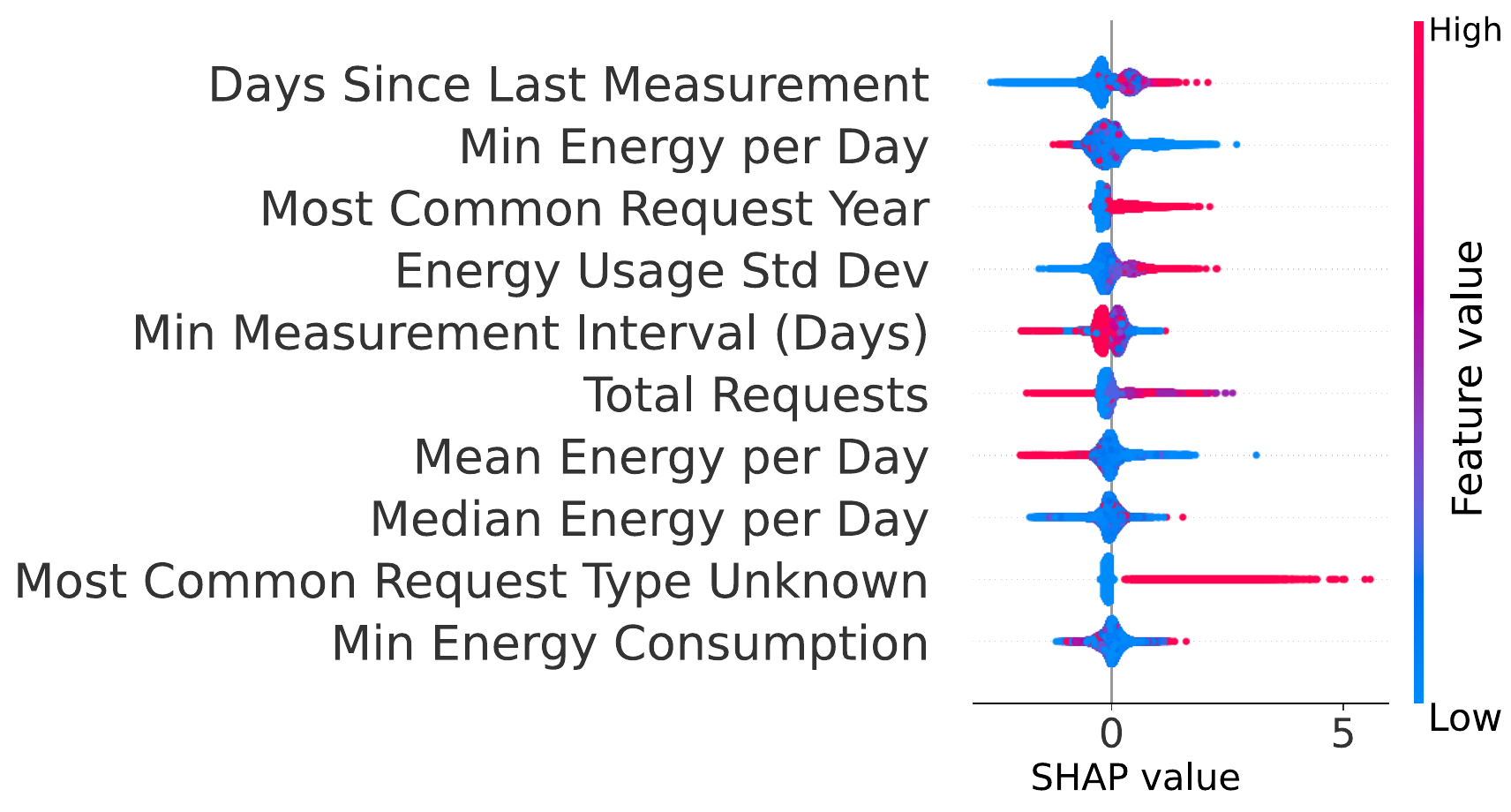}
    \caption{Shapley Values for Catboost}
    \label{fig:shap-catboost}
\end{figure}

Figures~\ref{fig:shap-xgb} and~\ref{fig:shap-catboost} present the SHAP summary plots for XGB and CB, respectively. These plots show both the magnitude and direction of each feature impact on the model output. Each point corresponds to a single prediction, with colors indicating the original feature value (blue = low, red = high). Features are ranked by mean absolute SHAP value.
A larger absolute SHAP value indicates a stronger influence of that feature on the model's prediction for a specific instance. The sign (positive or negative) of the SHAP value indicates whether the feature contributes to pushing the prediction the negative or the positive class. For example, if a red point (high feature value) lies far to the right, it means that a high value of that feature strongly increases the predicted probability of the NTL class. Conversely, a blue point on the left would imply that a low feature value decreases the prediction. In this way, both global importance and individual feature behavior can be interpreted.

In both models, operational features such as \texttt{Total Requests}, \texttt{Unique Request Months} appear among the most influential. These results indicate that unusual or excessive interactions with the utility provider are strong indicators of fraudulent behavior. Features like \texttt{Days since last measurement}, \texttt{Mean Daily Consumption}, and \texttt{Standard Deviation of Daily Consumption} are also prominent, highlighting the predictive power of temporal and variability-related consumption statistics.

\begin{figure}[!tbp]
    \centering        
    \includegraphics[width=0.8\columnwidth]{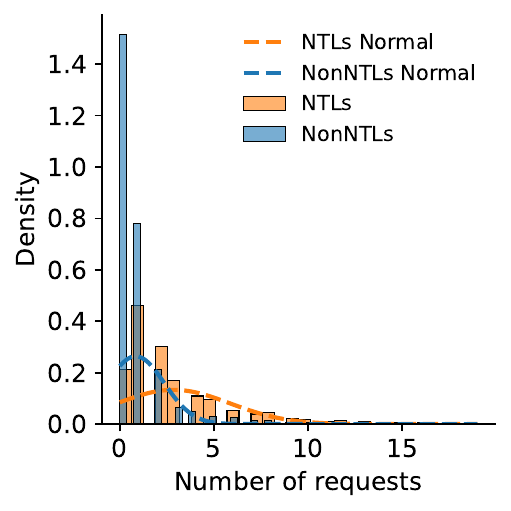}
    \caption{Distribution Comparison of Number of Requests between NTL and NonNTL cases.}
    \label{fig:dist_number_of_requests}
\end{figure}

\begin{figure}[!tbp]
    \centering        
    \includegraphics[width=0.8\columnwidth]{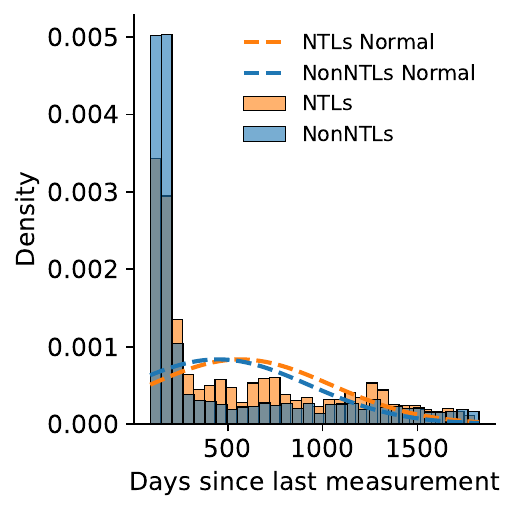}
    \caption{Distribution Comparison of Days Since Last Measurement between NTL and NonNTL cases.}
    \label{fig:dist_days_since_last_measurement}
\end{figure}

To conduct a more detailed analysis of these patterns, Figures~\ref{fig:dist_number_of_requests} and~\ref{fig:dist_days_since_last_measurement} present the distributions of \texttt{Total Requests} and \texttt{Days since last measurement} features, contrasting NTLs with non-NTLs. The visual analyses indicate a marginal rightward shift in the distribution for these features, suggesting an increased likelihood of an NTL occurrence correlating with a higher number of requests or a more extended period since the last measurement, as also inferred by the SHAP values.

\begin{figure}[!tbp]
    \centering        
    \includegraphics[width=\columnwidth]{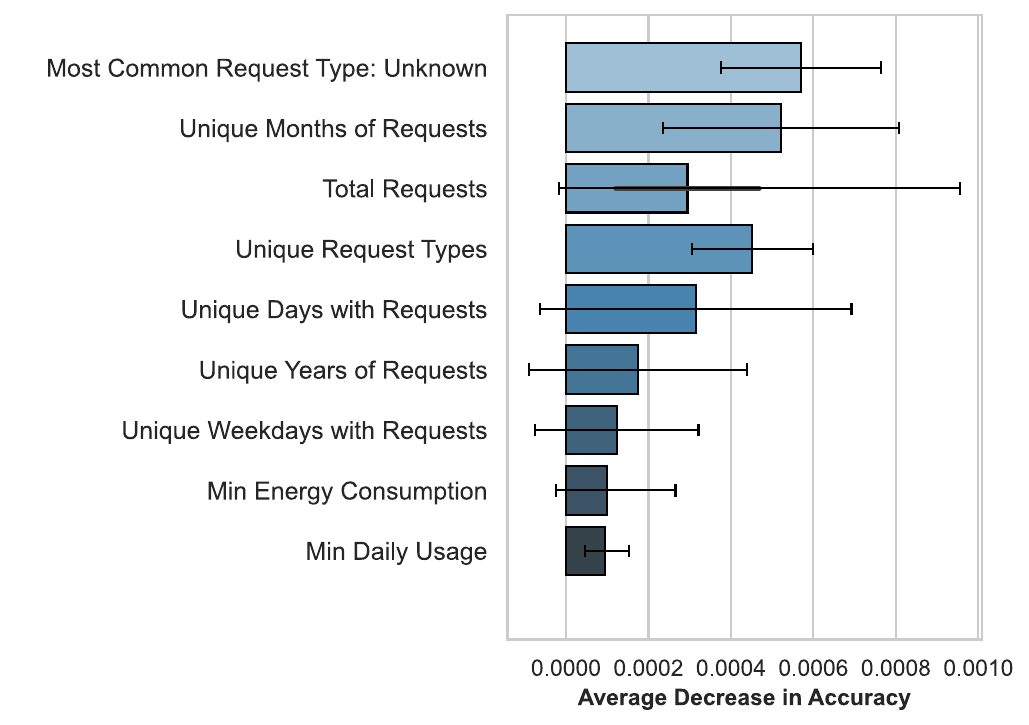}
    \caption{Permutation Importance for XGB}
    \label{fig:perm-xgb}
\end{figure}

\begin{figure}[!tbp]
    \centering        
    \includegraphics[width=\columnwidth]{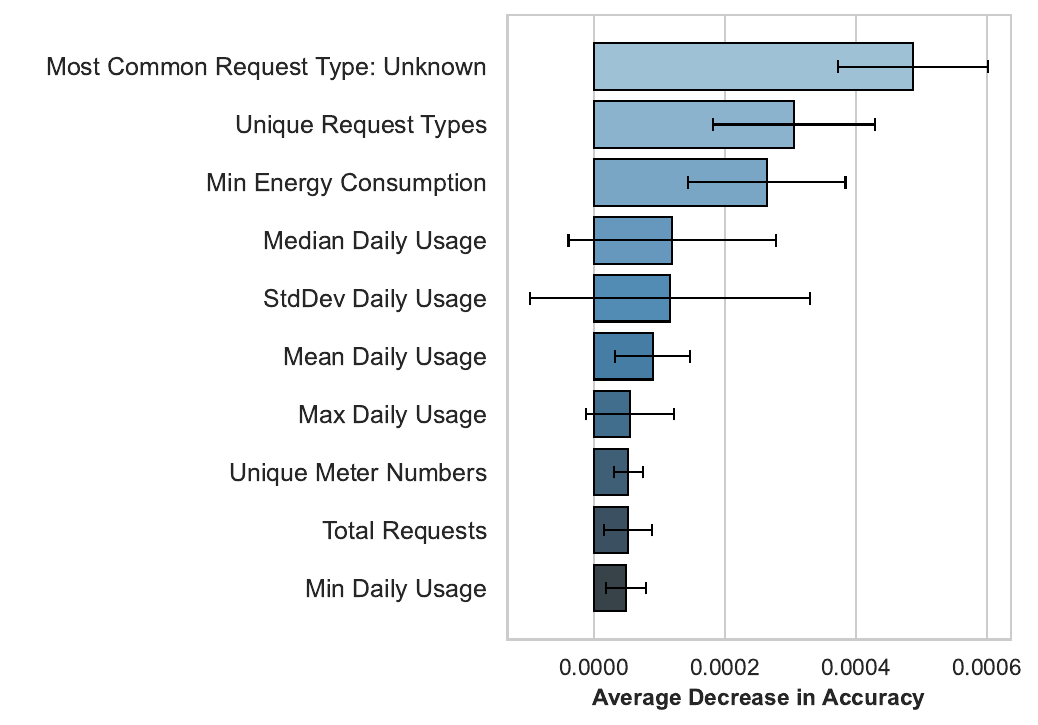}
    \caption{Permutation Importance for Catboost}
    \label{fig:perm-catboost}
\end{figure}

Complementing the SHAP results, permutation importance plots (Figures~\ref{fig:perm-xgb} and~\ref{fig:perm-catboost}) confirm the dominance of administrative and request-related features. For both XGB and CB, features related to Requests made to the provider cause the greatest performance drops when shuffled, while the second most important set of features are those that are directly related with the consumption patterns. These findings not only validate the SHAP insights but also provide actionable intelligence: by monitoring patterns of customer interactions and energy variability, utilities can focus inspections on higher-risk cases.
It should be noted that the reported feature importance reflects predictive associations rather than causal relationships. In particular, request-derived and representation-related variables may capture operational or administrative processes associated with customer interactions and utility investigations, rather than constituting direct causes of non-technical losses. Consequently, these variables should be interpreted as valuable indicators for prioritizing inspections and supporting decision-making, rather than evidence of causal mechanisms underlying electricity theft.

\begin{figure}[!tbp]
    \centering        
    \includegraphics[width=\columnwidth]{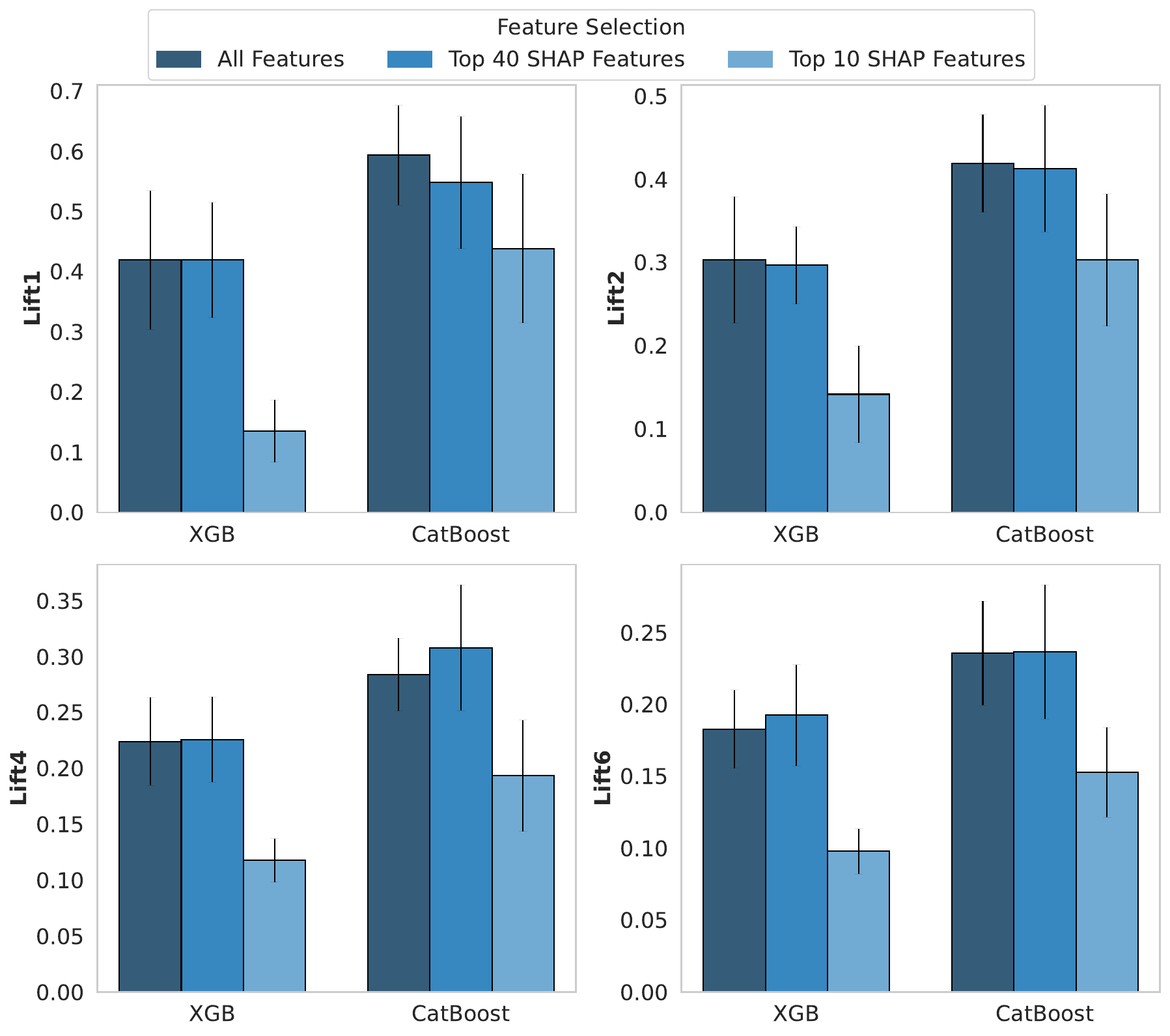}
    \caption{Ablation Study Lift Scores using different number of features}
    \label{fig:ablation}
\end{figure}

Finally, in order to further assess the above findings and evaluate the robustness of our models, we used the SHAP-based feature rankings to train models on reduced feature sets. Figure~\ref{fig:ablation} presents the Lift scores obtained for XGBoost (XGB) and CatBoost models when trained on three different feature configurations: (i) using the full set of features, (ii) using only the top 40 features according to SHAP importance, and (iii) using only the top 10 SHAP-ranked features. The Lift scores are reported for thresholds at 10\% (Lift1), 20\% (Lift2), 40\% (Lift4), and 60\% (Lift6), providing insight into how well the models prioritize NTL detection under different levels of inspection coverage.

From the results, CatBoost consistently demonstrates strong performance across all feature configurations, reinforcing its status as the most effective model in our study. Interestingly, using the top 40 SHAP features results in comparable, and in some cases even slightly improved, Lift scores relative to using the full feature set. For example, at the Lift4 and Lift6 thresholds, the CatBoost model trained on the top 40 features achieves slightly higher Lift values than when using all features, while also reducing feature dimensionality. This suggests that a carefully selected subset of informative features can maintain, or even enhance, the model ability to prioritize high-risk NTL cases.

Conversely, the model performance noticeably declines when only the top 10 features are used, particularly at lower thresholds (Lift1 and Lift2). This indicates that while a small set of highly ranked features contributes significantly to model decisions, additional information from the broader feature set is necessary for robust prioritization, especially in the critical top 10–20\% of ranked instances where inspection efforts are most focused.

A similar trend is observed for the XGBoost model. When restricted to the top 40 features, performance remains relatively stable compared to using all features, with only minor variations in Lift scores.

These findings highlight the balance between maintaining model accuracy and simplifying the feature space, offering a realistic pathway toward more transparent and deployable ML solutions for electricity theft detection.

Taken together, these results underscore the value of explainability in NTL detection. Not only do SHAP and permutation importance metrics help us understand what the models are learning, but they also point toward behavioral and operational signals that are more consistent and actionable than pure consumption volume or frequency alone. This supports the broader goal of moving from black-box prediction toward transparent, human-understandable decision systems.

\section{Conclusions \& Future Work} \label{sec:conclusions}

In this work, we presented an explainable ML framework for detecting NTLs in power distribution systems, leveraging traditional metering data in combination with operational and administrative indicators. Using a real-world dataset, we conducted an extensive comparative analysis of multiple ML models, ranging from interpretable linear classifiers to advanced ensemble algorithms and transformer-based deep learning architectures.

Our results demonstrate that ensemble models, particularly CatBoost, consistently achieved the highest average performance across multiple experimental runs in terms of both predictive accuracy and prioritization effectiveness. The CatBoost model achieved the highest Lift scores across different thresholds, successfully identifying a significant proportion of confirmed NTL cases within a small prioritized subset of the customer base. Furthermore, by integrating explainability tools such as SHAP values and Permutation Importance, we provided actionable insights into the most influential features driving model predictions. Administrative records, especially service requests and irregular interaction patterns with the utility provider, emerged as strong indicators of fraudulent behavior, alongside variability and timing aspects of energy consumption.

Ablation studies further confirmed that models trained on a reduced feature set, as derived from SHAP importance rankings, retain competitive performance while enhancing transparency and efficiency. This finding underscores the potential for deploying streamlined, interpretable NTL detection systems that balance accuracy with operational feasibility.

Despite the promising results, some limitations should be acknowledged. Firstly, the ground-truth labels are based on confirmed NTL cases identified through HEDNO inspections. Consequently, some fraudulent customers may remain undetected and therefore be included in the negative class, introducing label uncertainty. Secondly, the available labels originate from historical inspection campaigns, which may reflect HEDNO's inspection strategy rather than a random sample of the customer population, potentially introducing selection bias into the training data. Finally, although the proposed methodology is generic, its performance was evaluated using data from a single distribution system operator. Therefore, additional validation on datasets from utilities operating under different customer behavior patterns, regulatory frameworks, and metering infrastructures is required to fully assess the generalizability of the proposed approach.

Future work could enhance NTL detection by integrating richer data sources (e.g., smart meter readings, geospatial data). Although the proposed framework is specifically designed for conventional metering infrastructure, it can be naturally extended to smart grid environments where higher-resolution measurements are available. In such settings, additional temporal and contextual features, including hourly or sub-hourly consumption profiles, weather conditions, calendar effects, and time-of-day consumption patterns, could be incorporated to further improve detection performance. Furthermore, the richer data provided by AMI would enable the use of sequence-based learning models capable of capturing fine-grained temporal consumption behavior.
Moreover, adopting temporal or graph-based models could uncover complex patterns. Incorporating human-in-the-loop methods and systematically evaluating model interpretability across scenarios are also key steps toward building more trustworthy and effective AI systems in energy applications.

In summary, this study contributes to the growing body of research on explainable NTL detection and highlights the feasibility of deploying effective, interpretable ML models even in data-limited environments with traditional metering infrastructure. Our findings provide a strong foundation for future work towards more accurate, transparent, and operationally viable solutions to combat electricity theft and improve grid reliability.

\section*{CRediT authorship contribution statement}
\textbf{Nikolaos Pavlidis:} Conceptualization, Methodology, Software, Formal analysis, Investigation, Writing - Original Draft, Writing - Review \& Editing, Visualization. \textbf{Christos L. Athanasiadis:} Methodology, Software, Validation, Writing - Original Draft, Writing - Review \& Editing. \textbf{Vasileios Perifanis:} Formal analysis, Software, Validation, Writing - Review \& Editing, Supervision, Project administration. \textbf{Pavlos S. Efraimidis:} Conceptualization, Resources, Writing - Review \& Editing, Supervision, Project administration. \textbf{Theofilos Papadopoulos:} Conceptualization, Resources, Writing - Review \& Editing, Supervision, Project administration. 

\section*{Declaration of Competing Interest}
The authors declare that they have no known competing financial interests or personal relationships that could have appeared to influence the work reported in this paper.

\FloatBarrier
\bibliographystyle{model1-num-names}

\bibliography{main}

\bio{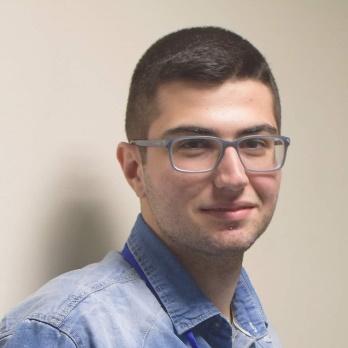}
Nikolaos Pavlidis is a PhD student at the Dept. of Electrical and Computer Engineering of the Democritus University of Thrace (Greece) and holds a BSc from the same department with honors. His main research interests are: federated learning, IoT, carbon aware computations and graph-based machine learning algorithms.
\endbio

\bio{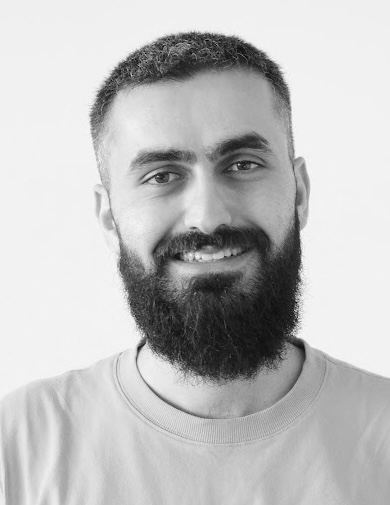}
Christos L. Athanasiadis received the Dipl.Eng. degree from the School of Electrical and Computer Engineering, Aristotle University of Thessaloniki, Greece, in 2019, achieving the highest GPA (9.79/10) in the department’s history. He is currently pursuing the Ph.D. degree in SM data analytics with the Department of Electrical and Computer Engineering, Democritus University of Thrace, Greece. Since 2019, he has been with NET2GRID B.V., Thessaloniki, Greece. His research interests are SM data analytics, energy disaggregation, and machine learning. He received the ‘Energies 2021 Best Paper Award’ for his real-time load monitoring systems research.
\endbio

\bio{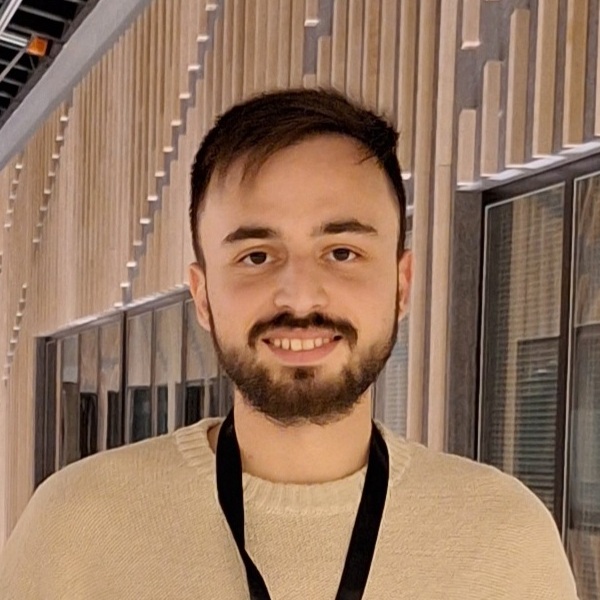}
Vasileios Perifanis is a Post-doc Researcher. He received his PhD from the Dept. of Electrical and Computer Engineering of the Democritus University of Thrace (Greece). He has a strong background in machine learning, with a focus on privacy-preserving federated learning, distributed and efficient computations.
\endbio

\bio{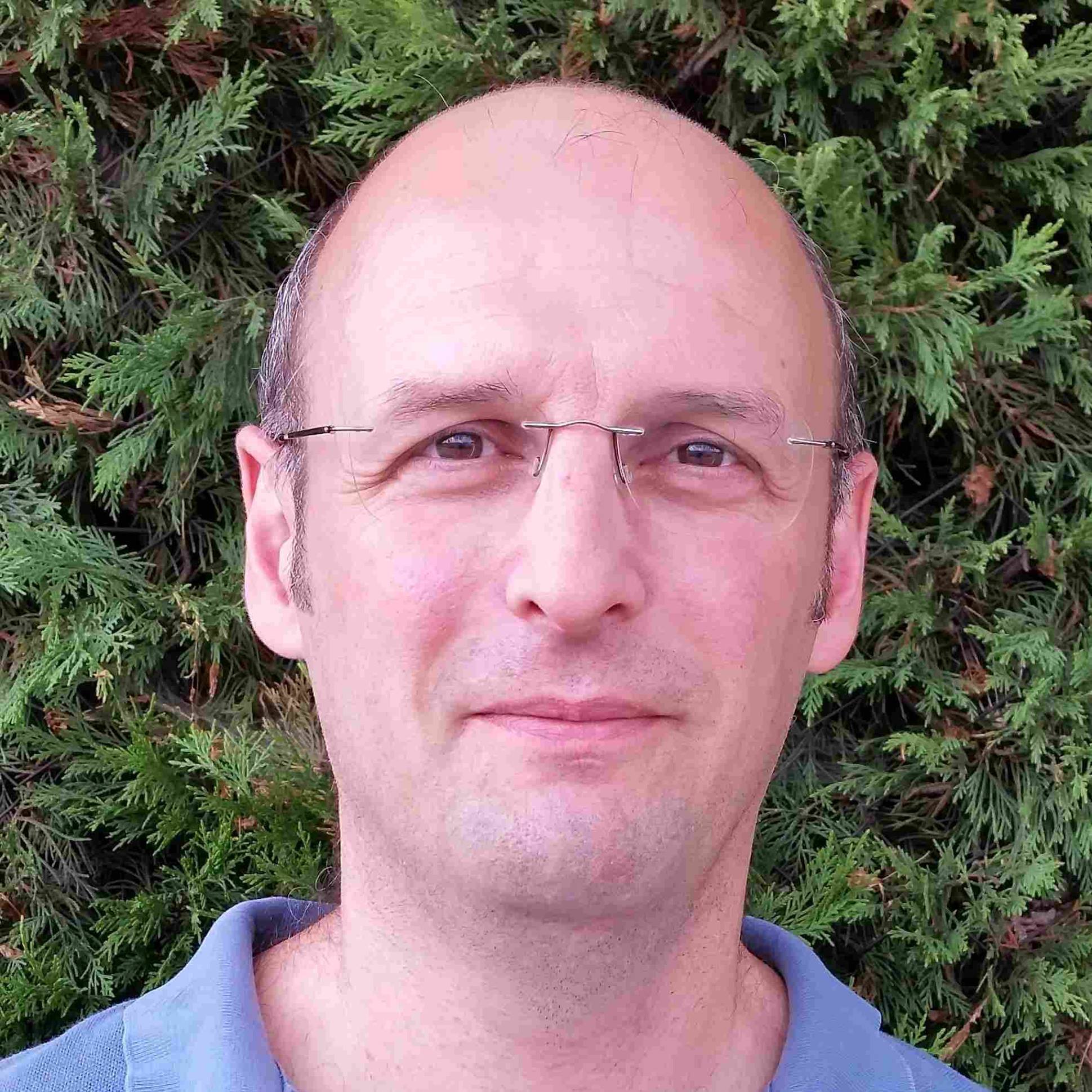}
Pavlos S. Efraimidis is a Professor of Computer Science at the Dept. of Electrical and Computer Engineering of the Democritus University of Thrace (Greece) and an Adjunct Researcher of the Athena Research Center. He received his PhD in Informatics in 2000 from the Univ. of Patras and the diploma of Computer Engineering and Informatics from the same university in 1995. His current research interests are in the fields of design and analysis of algorithms, graph theory and network analysis, federated learning, and algorithmic aspects of privacy.
\endbio

\bio{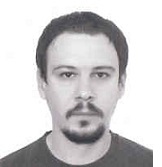}
Theofilos A. Papadopoulos received the Dipl.Eng. and Ph.D. degrees from the School of Electrical and Computer Engineering, Aristotle University of Thessaloniki, Greece, in 2003 and 2008, respectively, where he is currently an Associate Professor with the Power Systems Laboratory, Department of Electrical and Computer Engineering. His special interests are power systems modeling, computation of electromagnetic transients and power system dynamic analysis. He received the Basil Papadias Award at the IEEE PowerTech ‘07 Conference and was also the recipient of several best paper awards at international conferences.
\endbio

\end{document}